\documentclass[10pt,letterpaper]{article}

\usepackage[submission]{lllab} 

\title{LLScenes: A Dataset of High-Fidelity 3D Scenes Modeled Agentically from Real-World Scans}
\lllabshorttitle{LLScenes: A Dataset of High-Fidelity 3D Scenes Modeled Agentically from Real-World Scans}
\lllabtype{TECHNICAL REPORT}
\lllabstatus{}
\lllabpdfauthors{Yuheng Liu, Yuelin Xin, Baihan Yang, Chen Wang, Xin Lin, Tiexin Li, Xinke Li}

\author{%
  \textbf{Yuheng Liu}\textsuperscript{1,4,*}\quad
  \textbf{Yuelin Xin}\textsuperscript{1,4,*}\quad
  \textbf{Baihan Yang}\textsuperscript{2,4}\quad
  \textbf{Chen Wang}\textsuperscript{3,4}\quad \\
  \textbf{Xin Lin}\textsuperscript{2,4}\quad
  \textbf{Tiexin Li}\textsuperscript{4}\quad
  \textbf{Xinke Li}\textsuperscript{4}\quad
  \\[-1pt]
  {\small\color{LLMuted}
    \textsuperscript{1}UC Irvine\quad
    \textsuperscript{2}UC San Diego\quad
    \textsuperscript{3}University of Pennsylvania\quad
    \textsuperscript{4}LLLab
    }\\[-1pt]
  {\small\color{LLMuted} * Denotes equal contribution.}
}
\date{December 2026}

\lllabproject{https://lllab.org/project/llscenes}
\lllabdata{https://huggingface.co/datasets/lllab/LLScenes}
\lllabcode{https://github.com/lllab-org/llscenes}

\lllababstract{%
  We present LLScenes, a collection of editable 3D scenes reconstructed from images of real environments. The models reproduce the captured views and provide a starting point for physical simulation. The first release includes 1,000 outdoor scenes from DL3DV and 1,000 indoor scenes from ScanNet++. For each scene, a coding agent estimates the layout from multiple views and writes Python code to construct the geometry, assign materials, and set up lighting. It then renders the scene from the original camera viewpoints and compares the results with the source images to guide further revisions. We review every scene manually before release. Each Blender project preserves the camera trajectory alongside the geometry, materials, and lighting. Users can edit individual objects, add joints and physical properties, and render the resulting changes from the original viewpoints.
}

\begin{document}

\maketitle

\suppressfloats[t] 
\begin{figure}[t]
  \centering
  \includegraphics[width=\linewidth]{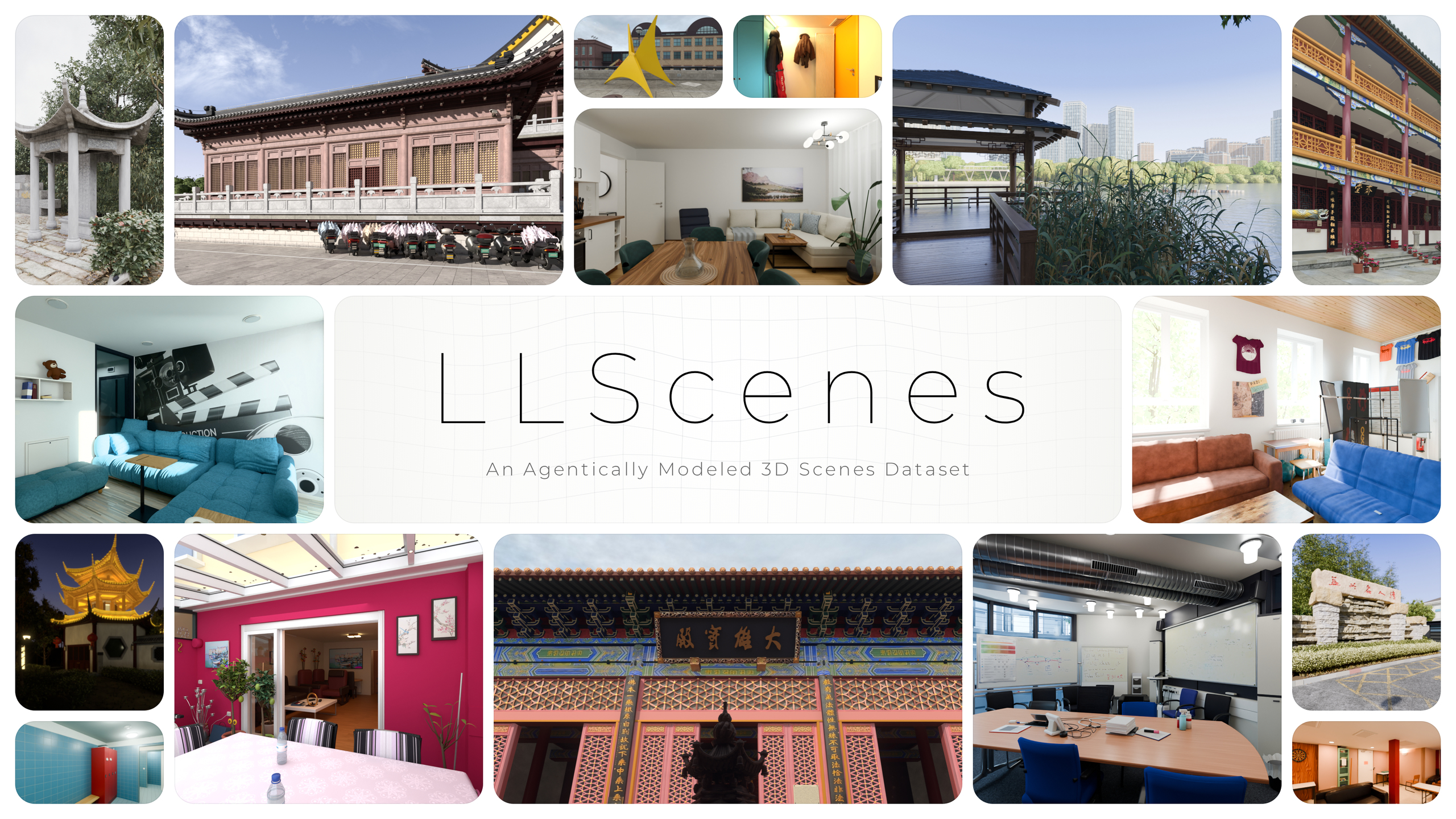}
  \caption{\textbf{LLScenes.} These Blender renders show editable 3D models that coding agents built from multi-view photographs of real indoor and outdoor scenes.}
  \label{fig:teaser}
\end{figure}

\section{Introduction}
\label{sec:introduction}

A video can show a closed door from many angles. How far will it swing when a robot pushes it? To simulate this interaction, we need to know which parts move with the door, where it pivots, and how it responds to contact. The layout of the room matters too. A chair behind the door may stop it halfway.

We built \textbf{LLScenes} to reconstruct the settings for such interactions from photographs and video. Our goal is to reproduce the captured views while keeping individual objects editable. This lets a researcher move the chair, inspect the space behind the door, and use the same geometry to set up a physical simulation.

The representation we choose determines which of these operations are possible. NeRF and 3D Gaussian Splatting synthesize new views of a scene \citep{mildenhall2020nerf,kerbl2023gaussian}. SuGaR extracts meshes from surface-aligned Gaussians \citep{guedon2024sugar}, while nvdiffrec jointly recovers meshes, materials, and lighting from images \citep{munkberg2022extracting}. Object-level editing requires associating geometry with individual objects \citep{kobayashi2022decomposing,ye2024grouping}. Physical simulation further requires specifying how those objects can move and interact \citep{meng2026simnetpp}.

Our approach draws on the way artists build scenes in 3D software. Datasets such as 3D-FRONT provide furnished interiors assembled from individual assets \citep{fu2021front}. We use Blender to build similarly editable models of specific places, matching the layout, surface textures, and lighting across multiple views.

Recent work has shown that multimodal coding agents can construct and refine 3D scenes by writing and executing Blender scripts \citep{hu2024scenecraft,xue2026sceneanything}. In our workflow, the agent uses multiple views to establish the layout and build an initial model. It then renders the model from the estimated camera poses and compares the results with the corresponding photographs. Differences in contours, surface appearance, and shadows guide revisions to the geometry, materials, and lighting.

The first release of LLScenes includes 1,000 outdoor scenes from DL3DV and 1,000 indoor scenes from ScanNet++ \citep{ling2024dl3dv,yeshwanth2023scannetpp}. We manually review each scene before releasing its Blender project, GLB model, camera trajectory, and rendered video. Each project retains the meshes, materials, lighting, camera trajectory, and any volumetric objects used in the scene. In future releases, we plan to refine existing models and add new scenes.

\section{Related Work}
\label{sec:related}

\lllabterm{3D scene datasets.}
3D-FRONT pairs professionally designed interiors with textured furniture \citep{fu2021front}. To model real rooms, Scan2CAD aligns CAD models with objects in scans \citep{avetisyan2019scan2cad}. Given aligned geometry, OpenRooms varies materials and lighting for inverse rendering \citep{li2021openrooms}, while PhotoScene fits them to reference photographs \citep{yeh2022photoscene}. Virtual KITTI recreates driving sequences along the original camera paths \citep{gaidon2016virtual}. RenderBench pairs renders with held-out real videos to evaluate render-to-real transfer \citep{qiu2026renderbench}.

\lllabterm{3D modeling with coding agents.}
SceneCraft checks layouts against text descriptions \citep{hu2024scenecraft}, while VIGA revises scene code by comparing renders with a reference image \citep{yin2026viga}. With video, SceneAnything estimates camera poses, depth, and masks to guide Blender scripting \citep{xue2026sceneanything}. Artisan3D uses multi-view feedback to identify errors in geometry, materials, and lighting \citep{fu2026artisan3d}. SceneWright evaluates geometry and rendered views in synthetic outdoor scenes \citep{zhang2026scenewright}. AgentReconArena assesses geometry, layout, and visual fidelity in real \mbox{ScanNet++} interiors \citep{li2026agentreconarena}.

\lllabterm{Scene datasets built with multimodal agents.}
SimNet++ uses multimodal agents to reconstruct ScanNet++ interiors for physical simulation, explicitly modeling object parts, joints, and physical properties \citep{meng2026simnetpp}. LIVIN combines agent-based modeling with human review at each stage to recreate lived-in homes \citep{xu2026livin}. In LLScenes, outdoor videos from DL3DV and indoor photographs from ScanNet++ guide both scene layout and appearance \citep{ling2024dl3dv,yeshwanth2023scannetpp}. We retain the camera trajectory for comparison with the source images and provide editable meshes to which users can add physical properties and motion constraints.

\section{Dataset Construction}
\label{sec:method}

We use Codex with GPT-6.3 Astra \citep{openai2026astra} and \texttt{xhigh} reasoning effort for all scenes. A single agent uses the source images to build and refine each Blender model before human review. The average cost of model inference is approximately US\$10 per scene.

\begin{figure}[!ht]
  \centering
  \includegraphics[width=\linewidth]{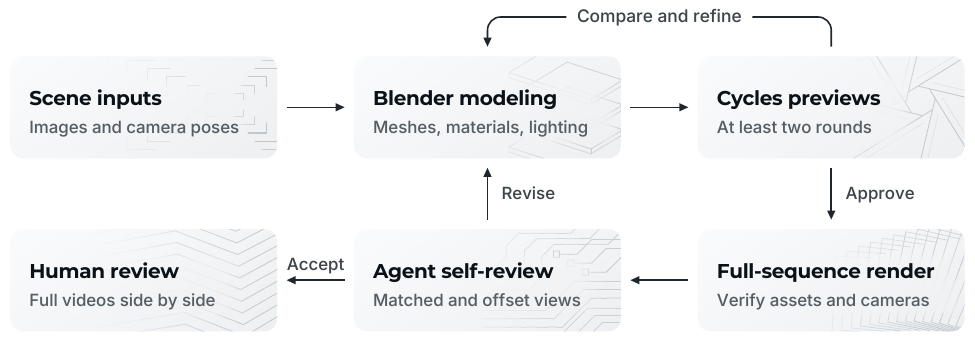}
  \caption{\textbf{LLScenes construction pipeline.} The agent iteratively refines each Blender scene by comparing preview renders with the source photographs and inspecting nearby viewpoints for geometric errors. After rendering the full camera trajectory, the agent reviews sampled frames and either revises the scene or submits the complete sequence for human review.}
  \label{fig:construction-pipeline}
\end{figure}

\subsection{Scene Selection and Data Preparation}

For this release, we select 1,000 outdoor scenes from DL3DV \citep{ling2024dl3dv} and 1,000 indoor scenes from ScanNet++ \citep{yeshwanth2023scannetpp}. For each scene, we use the camera intrinsics and poses to reproduce the original viewpoints in Blender.

\subsection{Agent-Based Scene Modeling}

\lllabterm{Spatial layout.} The agent starts with an overview of evenly sampled frames and can inspect individual images and crops at higher resolution. It estimates the size and spacing of major structures by tracking landmarks across views and checking which surfaces occlude one another. Estimated inverse depth, when available, provides an additional cue to relative distance.

\lllabterm{Geometry and appearance.} The agent writes a Python script to build meshes in the coordinate system of the camera trajectory. It can control the dimensions and spacing of repeated elements such as windows and railings through shared parameters. Close views guide the modeling of surface texture and wear, while shadows and reflections across views inform the choice of lighting and materials.

\lllabterm{Modeling constraints.} We require the agent to build explicit meshes for the main structures in each scene. It may extract surface textures from the photographs, but it may not use full-frame image projections or depth slices in place of scene geometry.

\subsection{Rendering and Iterative Refinement}

\lllabterm{Preview and revision.} For each preview, the system runs the script in an empty Blender scene. A typical Blender Cycles preview includes eight views along the camera trajectory and three slightly offset from it. The agent compares the first set with the corresponding photographs to check silhouettes, occlusion boundaries, textures, and shadows. It uses the offset views to spot gaps between surfaces and floating geometry. We require at least two preview rounds. Between rounds, the agent records discrepancies by frame and proposes corrections. It then updates the script or assets and checks the changes from the same viewpoints.

\lllabterm{Full-sequence review.} Once the agent approves the preview, the system renders the scene along the entire camera trajectory. The same agent inspects sampled pairs of photographs and renders, along with the offset views. To guide inspection, the system flags the frame with the largest mean absolute RGB error between the render and the photograph. The agent can examine additional frames, then approve the scene, revise it, or defer judgment if the evidence is insufficient. Each revision triggers a new preview and a full render for review.

\subsection{Quality Control and Human Review}

We check that each Blender project contains renderable meshes and that all textures are packed. We reopen the project in Blender to verify the camera pose and focal length at every frame. We also check that the rendered sequence includes every frame in the original order.

The agent uses the sampled views to check the scene layout, object proportions, materials, and lighting against the photographs. Once the agent approves a scene, a human reviewer watches the rendered video alongside the original sequence from start to finish. We conduct this review for every scene before release.

\section{The LLScenes Dataset}
\label{sec:dataset}

\subsection{Dataset Composition}

\begin{figure}[htbp]
  \centering
  \includegraphics[width=\linewidth]{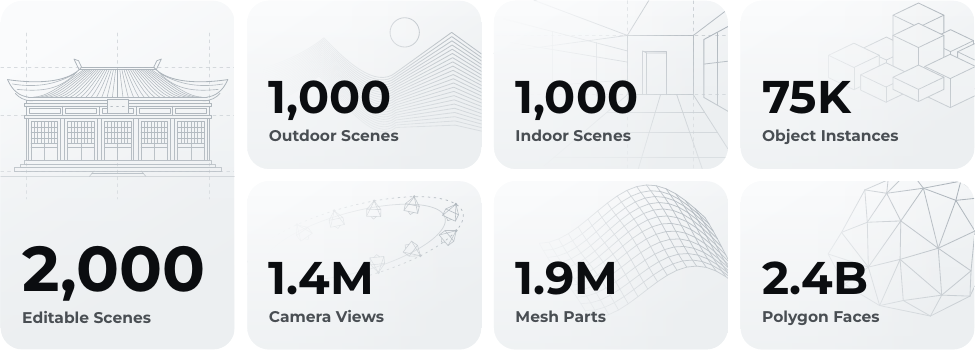}
  \caption{\textbf{Overview of LLScenes.} The first release of LLScenes includes 2,000 editable 3D scenes, evenly split between indoor and outdoor environments. The original camera trajectories span approximately 1.4 million views. The scenes contain about 1.9 million mesh parts and 2.4 billion polygon faces. We use Blender collections, object names, and spatial proximity to group these parts into an estimated 75,000 object instances.}
  \label{fig:composition}
\end{figure}

LLScenes contains 2,000 editable Blender scenes, each paired with the camera trajectory of the original capture (\cref{fig:composition}). The 1,000 outdoor scenes from DL3DV \citep{ling2024dl3dv} include streets, plazas, courtyards, and waterfront paths. The 1,000 indoor scenes from \mbox{ScanNet++} \citep{yeshwanth2023scannetpp} include offices, workshops, and living spaces (\cref{fig:teaser}).

Each view in LLScenes links a source image to its camera pose and intrinsics. In our modeling process, the agent uses these poses to interpret changes in perspective and occlusion across images and infer the scene layout. It then builds a single scene in Blender and refines it by comparing renders from the original viewpoints with the corresponding photographs.

\subsection{Scene Representation and Multi-View Correspondence}

LLScenes stores each reconstructed scene as a native Blender project with explicit meshes, materials, textures, light sources, and volumetric media. The scene geometry and the original camera trajectory share a common world coordinate system. Each project preserves the camera intrinsics and extrinsics for every view. Because all views share the same 3D assets, changes in perspective, occlusion, and reflections arise naturally as the camera moves through the scene.

From any camera pose, users can render RGB images, depth maps, surface normal maps, and object ID maps. These outputs align pixel by pixel within each view. Across views, the shared 3D geometry establishes correspondences between projections of the same surface points. Rendering along the original camera trajectory links these outputs to the corresponding photographs of the real scene.

\subsection{Modeling Quality}

\begin{figure}[!ht]
  \centering
  \includegraphics[width=\linewidth]{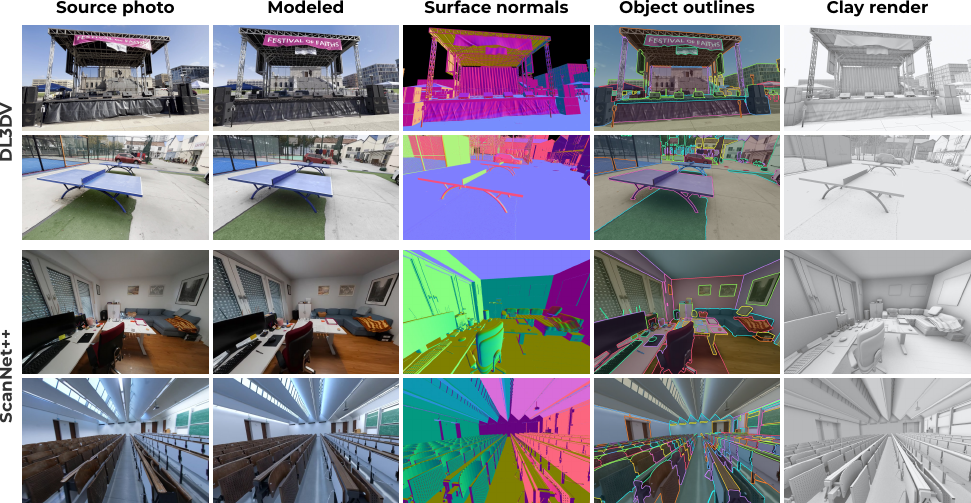}
  \caption{\textbf{Reconstruction quality in outdoor and indoor scenes.} The top two rows show scenes from DL3DV and the bottom two from ScanNet++. From left to right, each row shows the source photograph, an RGB render of the reconstruction, surface normals, object outlines (mesh parts grouped into instances), and a clay render, all from the same camera pose.}
  \label{fig:indoor-comparison}
\end{figure}

LLScenes faithfully reconstructs the overall layout and spatial structure of real-world scenes. In \cref{fig:indoor-comparison}, renders from the original camera poses closely match the photographs in object placement, relative scale, and occlusion. For repeated structures, the reconstructions capture how projected size and spacing decrease with depth. Differences are most apparent in fine geometric details, surface textures, and local illumination.

LLScenes also preserves high-quality geometry at the object level. The clay renders in \cref{fig:indoor-comparison} highlight geometric detail. Surface normals are uniform on planes, vary smoothly across curved surfaces, and change abruptly at creases. Colored outlines trace individual objects, each a separate mesh or group of meshes. Even when densely packed objects touch or occlude one another, users can independently transform each object and edit its geometry and materials in Blender.

\lllabterm{Evaluation.}
On \mbox{ScanNet++}, we compare 1,055,371 rendered frames with the input photographs for 1,000 scenes. We resize each undistorted photograph to match the $810 \times 540$ render and compute PSNR, SSIM \citep{wang2004ssim}, and AlexNet LPIPS \citep{zhang2018lpips} on the full image. Following CoAgent3D \citep{huang2026coagent3d}, we average over views within each scene, then equally over scenes.

\begin{figure}[!ht]
  \centering
  \includegraphics[width=\linewidth]{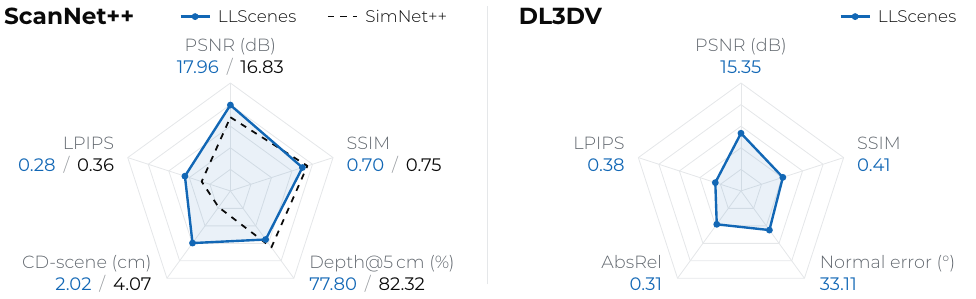}
  \caption{\textbf{Visual fidelity and geometry.} Labels show raw scores. Farther out is better. From center to rim, PSNR spans 10--20\,dB, SSIM 0--1, LPIPS and absolute relative depth error (AbsRel) 0.5--0, CD-scene 5--0\,cm, depth agreement 50--100\%, and normal error $60^\circ$--$0^\circ$. On \mbox{ScanNet++}, we use input photographs and depth panoramas from DSLR positions. \mbox{SimNet++} \citep[Table~2]{meng2026simnetpp} uses held-out photographs and scanner positions on nine validation scenes.}
  \label{fig:indoor-evaluation}
\end{figure}

Across indoor scenes, PSNR averages 17.96\,dB (\cref{fig:indoor-evaluation}). The middle half of the scenes fall between 16.64 and 19.06\,dB. For the two indoor examples in \cref{fig:indoor-comparison}, the home office averages 18.46\,dB and the lecture hall 16.85\,dB.

For the 951 scenes with public scans, we sample 100,000 points per scan mesh in proportion to surface area. The mean distance to the nearest modeled surface (CD-scene) is 2.02\,cm. We render panoramic depth maps of both meshes from up to eight DSLR camera positions per scene. On average, 77.80\% of pixels with valid scan depth agree within 5\,cm.

\subsection{Editability and Simulation}

\begin{figure}[!ht]
  \centering
  \includegraphics[width=\linewidth]{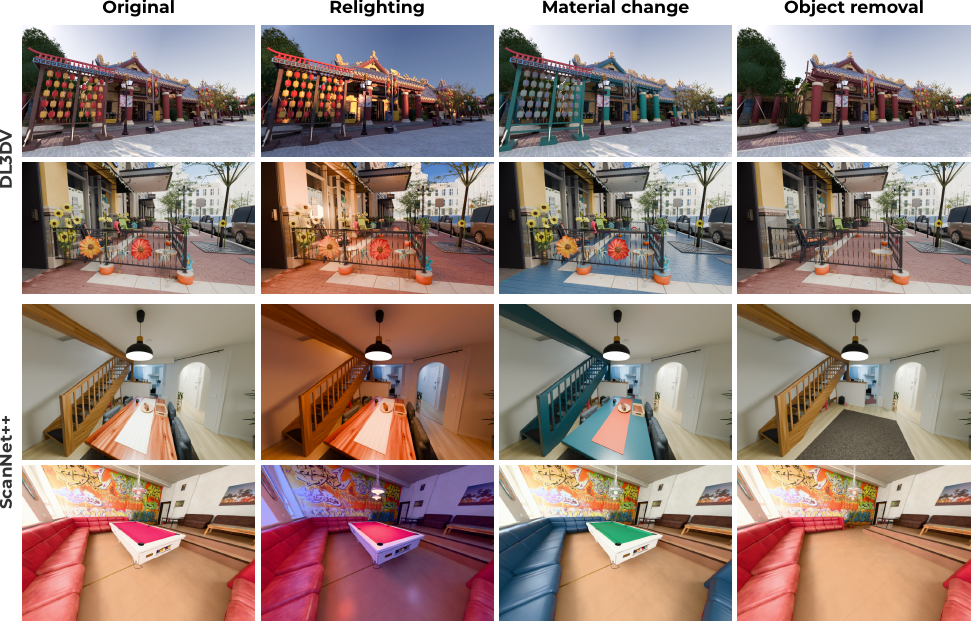}
  \caption{\textbf{Editability of outdoor and indoor scenes.} The top two rows show scenes from DL3DV and the bottom two from \mbox{ScanNet++}. From left to right, each row shows the original render and the results of relighting, changing materials, and removing objects. Each edit is applied independently at a fixed camera pose.}
  \label{fig:scene-edits}
\end{figure}

LLScenes provides independent control over lighting, materials, and geometry (\cref{fig:scene-edits}). Because edits are made directly in 3D, every view reflects the resulting changes in visibility and light transport between objects. The effects of a local edit can extend beyond the edited object's silhouette. Removing an object, for example, can change occlusion patterns, shadows, and reflections.

Rendering the original and edited scenes along the same camera trajectory yields frame-aligned pairs for training and evaluating image and video editing models. Prior work uses paired renders to train models to edit 3D scenes \citep{zhu2026jointedit3d}, relight multiple views consistently \citep{serrano2026synclight}, and remove objects along with their shadows and reflections from video \citep{miao2025rose}.

\lllabterm{Visual simulation.} Researchers can vary the layout of a room or the lighting along a street and replay the same camera trajectory. Synchronized RGB images, depth maps, surface normals, and object ID maps let them study how each change affects visual localization, 3D reconstruction, or navigation.

\lllabterm{Physical simulation.} In one of the restrooms we reconstructed, each of the five doors has its own hinge axis in Blender. As the entrance door opens, the handle and lock move with it while the frame stays fixed. Researchers can rotate the door to check whether it clears the nearby partitions and render the doorway at different angles. To predict how far the door swings when a robot pushes it, they would also need to define collision shapes, specify the door's mass and moment of inertia, and set the hinge limits and resistance.

\section{Conclusion}

We present LLScenes, a dataset of high-fidelity, editable 3D scenes built from multi-view images of real-world environments. For the first release, coding agents modeled 1,000 indoor and 1,000 outdoor scenes in Blender. We manually reviewed all 2,000 scenes. Each is available as a native Blender project with explicit geometry, materials, textures, lighting, and the original camera trajectory.

The original camera path lets researchers observe the same environment before and after an edit. The meshes also give researchers a starting point for physical simulation, with objects placed in the spatial context of the original capture.

\textbf{Limitations.} We evaluate static geometry and appearance. Some projects include pivots for moving parts, but the release lacks systematic annotations of joints, motion limits, and physical properties. Predicting how objects respond to forces will require validating these properties and testing motion and contact throughout each interaction.

\bibliographystyle{abbrvnat}
\bibliography{references}

@inproceedings{ling2024dl3dv,
  author = {Ling, Lu and Sheng, Yichen and Tu, Zhi and Zhao, Wentian and Xin, Cheng and Wan, Kun and Yu, Lantao and Guo, Qianyu and Yu, Zixun and Lu, Yawen and Li, Xuanmao and Sun, Xingpeng and Ashok, Rohan and Mukherjee, Aniruddha and Kang, Hao and Kong, Xiangrui and Hua, Gang and Zhang, Tianyi and Benes, Bedrich and Bera, Aniket},
  title = {{DL3DV-10K}: A Large-Scale Scene Dataset for Deep Learning-based {3D} Vision},
  booktitle = {{CVPR}},
  year = {2024}
}

@inproceedings{yeshwanth2023scannetpp,
  author = {Yeshwanth, Chandan and Liu, Yueh-Cheng and Nie{\ss}ner, Matthias and Dai, Angela},
  title = {{ScanNet++}: A High-Fidelity Dataset of {3D} Indoor Scenes},
  booktitle = {{ICCV}},
  year = {2023}
}

@article{xue2026sceneanything,
  author = {Xue, Bowen and Hadadan, Saeed and Rousselle, Fabrice and Montazeri, Zahra and Ramamoorthi, Ravi and Hasan, Milos},
  title = {{SceneAnything}: Agentic Reconstruction of Large-Scale Mesh Scenes from a Single Video},
  journal = {arXiv preprint arXiv:2611.25340},
  year = {2026}
}

@article{li2026agentreconarena,
  author = {Li, Haoxuan and Erko{\c c}, Ziya and Schwarz, Sebastian and Li, Lei and Dai, Angela and Nie{\ss}ner, Matthias},
  title = {{AgentReconArena}: Benchmarking {VLM} Agents on {3D} Reconstruction},
  journal = {arXiv preprint arXiv:2612.15179},
  year = {2026}
}

@inproceedings{mildenhall2020nerf,
  author = {Mildenhall, Ben and Srinivasan, Pratul P. and Tancik, Matthew and Barron, Jonathan T. and Ramamoorthi, Ravi and Ng, Ren},
  title = {{NeRF}: Representing Scenes as Neural Radiance Fields for View Synthesis},
  booktitle = {{ECCV}},
  year = {2020}
}

@article{kerbl2023gaussian,
  author = {Kerbl, Bernhard and Kopanas, Georgios and Leim{\"u}hler, Thomas and Drettakis, George},
  title = {{3D} Gaussian Splatting for Real-Time Radiance Field Rendering},
  journal = {ACM Transactions on Graphics},
  volume = {42}, number = {4}, year = {2023}
}

@inproceedings{avetisyan2019scan2cad,
  author = {Avetisyan, Armen and Dahnert, Manuel and Dai, Angela and Savva, Manolis and Chang, Angel X. and Nie{\ss}ner, Matthias},
  title = {{Scan2CAD}: Learning {CAD} Model Alignment in {RGB-D} Scans},
  booktitle = {{CVPR}},
  year = {2019}
}

@inproceedings{fu2021front,
  author = {Fu, Huan and Cai, Bowen and Gao, Lin and Zhang, Ling-Xiao and Wang, Jiaming and Li, Cao and Zeng, Qixun and Sun, Chengyue and Jia, Rongfei and Zhao, Binqiang and Zhang, Hao},
  title = {{3D-FRONT}: {3D} Furnished Rooms with {layOuts} and {semaNTics}},
  booktitle = {{ICCV}},
  year = {2021}
}

@inproceedings{hu2024scenecraft,
  author = {Hu, Ziniu and Iscen, Ahmet and Jain, Aashi and Kipf, Thomas and Yue, Yisong and Ross, David A. and Schmid, Cordelia and Fathi, Alireza},
  title = {{SceneCraft}: An {LLM} Agent for Synthesizing {3D} Scenes as {Blender} Code},
  booktitle = {{ICML}},
  pages = {19252--19282}, year = {2024}
}

@inproceedings{kobayashi2022decomposing,
  author = {Kobayashi, Sosuke and Matsumoto, Eiichi and Sitzmann, Vincent},
  title = {Decomposing {NeRF} for Editing via Feature Field Distillation},
  booktitle = {Advances in Neural Information Processing Systems},
  volume = {35},
  year = {2022}
}

@inproceedings{ye2024grouping,
  author = {Ye, Mingqiao and Danelljan, Martin and Yu, Fisher and Ke, Lei},
  title = {Gaussian Grouping: Segment and Edit Anything in {3D} Scenes},
  booktitle = {{ECCV}},
  year = {2024}
}

@inproceedings{li2021openrooms,
  author = {Li, Zhengqin and Yu, Ting-Wei and Sang, Shen and Wang, Sarah and Song, Meng and Liu, Yuhan and Yeh, Yu-Ying and Zhu, Rui and Gundavarapu, Nitesh and Shi, Jia and Bi, Sai and Yu, Hong-Xing and Xu, Zexiang and Sunkavalli, Kalyan and Ha{\v s}an, Milo{\v s} and Ramamoorthi, Ravi and Chandraker, Manmohan},
  title = {{OpenRooms}: An Open Framework for Photorealistic Indoor Scene Datasets},
  booktitle = {{CVPR}},
  year = {2021}
}

@article{zhang2026scenewright,
  author = {Zhang, Yuning and Chen, Haotian and Zhang, Yangmiao and Li, Tiexin and Zhu, Yuanbin and Gao, Xiaosong and Hu, Binxuan and Yu, Linxi and Huang, Weikai and Li, Xinke},
  title = {{SceneWright}: Benchmarking Coding Agents on Multi-View Procedural {3D} Modeling of Outdoor Scenes},
  journal = {arXiv preprint arXiv:2611.40692},
  year = {2026}
}

@article{meng2026simnetpp,
  author = {Meng, Quan and Jauhri, Snehal and Dai, Angela},
  title = {{SimNet++}: From Real Captures to Physically Interactive Worlds},
  journal = {arXiv preprint arXiv:2612.13621},
  year = {2026}
}

@article{wang2004ssim,
  author = {Wang, Zhou and Bovik, Alan C. and Sheikh, Hamid R. and Simoncelli, Eero P.},
  title = {Image Quality Assessment: From Error Visibility to Structural Similarity},
  journal = {IEEE Transactions on Image Processing},
  volume = {13},
  number = {4},
  pages = {600--612},
  year = {2004}
}

@inproceedings{zhang2018lpips,
  author = {Zhang, Richard and Isola, Phillip and Efros, Alexei A. and Shechtman, Eli and Wang, Oliver},
  title = {The Unreasonable Effectiveness of Deep Features as a Perceptual Metric},
  booktitle = {{CVPR}},
  year = {2018}
}

@inproceedings{munkberg2022extracting,
  author = {Munkberg, Jacob and Hasselgren, Jon and Shen, Tianchang and Gao, Jun and Chen, Wenzheng and Evans, Alex and M{\"u}ller, Thomas and Fidler, Sanja},
  title = {Extracting Triangular {3D} Models, Materials, and Lighting from Images},
  booktitle = {{CVPR}},
  pages = {8280--8290},
  year = {2022}
}

@inproceedings{guedon2024sugar,
  author = {Gu{\'e}don, Antoine and Lepetit, Vincent},
  title = {{SuGaR}: Surface-Aligned {Gaussian} Splatting for Efficient {3D} Mesh Reconstruction and High-Quality Mesh Rendering},
  booktitle = {{CVPR}},
  pages = {5354--5363},
  year = {2024},
  doi = {10.1109/CVPR52733.2024.00512}
}

@inproceedings{yeh2022photoscene,
  author = {Yeh, Yu-Ying and Li, Zhengqin and Hold-Geoffroy, Yannick and Zhu, Rui and Xu, Zexiang and Ha{\v s}an, Milo{\v s} and Sunkavalli, Kalyan and Chandraker, Manmohan},
  title = {{PhotoScene}: Photorealistic Material and Lighting Transfer for Indoor Scenes},
  booktitle = {{CVPR}},
  pages = {18562--18571},
  year = {2022}
}

@inproceedings{gaidon2016virtual,
  author = {Gaidon, Adrien and Wang, Qiao and Cabon, Yohann and Vig, Eleonora},
  title = {Virtual Worlds as Proxy for Multi-Object Tracking Analysis},
  booktitle = {{CVPR}},
  pages = {4340--4349},
  year = {2016},
  doi = {10.1109/CVPR.2016.470}
}

@inproceedings{yin2026viga,
  author = {Yin, Shaofeng and Ge, Jiaxin and Wang, Zora Zhiruo and Wang, Chenyang and Li, Xiuyu and Black, Michael J. and Darrell, Trevor and Kanazawa, Angjoo and Feng, Haiwen},
  title = {Vision-as-Inverse-Graphics Agent via Interleaved Multimodal Reasoning},
  booktitle = {{ECCV}},
  pages = {557--575},
  year = {2026},
  doi = {10.1007/978-3-032-37464-6_30}
}

@article{fu2026artisan3d,
  author = {Fu, Yu and Ravikumar, Mohana Kannan and Rathore, Tanishq Singh and Cho, Sunghyun and Ramamoorthi, Ravi and Chandraker, Manmohan},
  title = {{Artisan3D}: Reconstructing {3D} Indoor Scenes with Agents that Disambiguate Geometry, Materials, and Lighting},
  journal = {arXiv preprint arXiv:2612.14445},
  year = {2026}
}

@article{xu2026livin,
  author = {Xu, Peijun and Nie, Chuansen and Liu, Jingyang and He, Yiyang and Bai, Yinuo and Shao, Kuixiang and Jiao, Yuyang and Xia, Kuanhao and Zhu, Jiayi and Yang, Zitian and Zhang, Yanqi and Tan, Tianye and Di, Shuwei and Xu, Junyi and Wang, Kai and Xu, Lan and Yu, Jingyi and Gu, Jiayuan},
  title = {{LIVIN}: Benchmarking Spatial and Embodied Intelligence in Digital Twins of Lived-In Homes},
  journal = {arXiv preprint arXiv:2610.12069},
  year = {2026}
}

@article{qiu2026renderbench,
  author = {Qiu, Dicong and Xu, Zhiyuan and Liu, Yaosheng and Han, Feng and Ye, Bo},
  title = {{RenderBench}: Benchmarking Render-to-Real Video Transfer with Reconstructed Digital Twins},
  journal = {arXiv preprint arXiv:2610.08684},
  year = {2026}
}

@misc{openai2026astra,
  author = {{OpenAI}},
  title = {Introducing {GPT-6.3 Astra}},
  year = {2026},
  url = {https://openai.com/index/introducing-gpt-6-3-astra/}
}

@article{huang2026coagent3d,
  author = {Huang, Ziyang and Xu, Kaiming and Han, Yizhao and Yang, Xuan and Long, Xiaoxiao},
  title = {{CoAgent3D}: Relation-Guided Cooperative Repair for Agentic {3D} Scene Reconstruction},
  journal = {arXiv preprint arXiv:2611.41251},
  year = {2026}
}

@article{zhu2026jointedit3d,
  author = {Zhu, Xinnan and Xu, Ruijie and Ying, Jiayu and Dong, Daoguo and Xu, Jiachen and Xie, Yuan and Tan, Xin},
  title = {{JointEdit3D}: Feed-Forward {3D} Scene Editing in a Unified Latent Space},
  journal = {arXiv preprint arXiv:2606.13345},
  year = {2026}
}

@inproceedings{serrano2026synclight,
  author = {Serrano-Lozano, David and Bhattad, Anand and Herranz, Luis and Lalonde, Jean-Fran{\c c}ois and Vazquez-Corral, Javier},
  title = {{SyncLight}: Single-Edit Multi-View Relighting},
  booktitle = {Advances in Neural Information Processing Systems},
  year = {2026}
}

@inproceedings{miao2025rose,
  author = {Miao, Chenxuan and Feng, Yutong and Zeng, Jianshu and Gao, Zixiang and Liu, Hantang and Yan, Yunfeng and Qi, Donglian and Chen, Xi and Wang, Bin and Zhao, Hengshuang},
  title = {{ROSE}: Remove Objects with Side Effects in Videos},
  booktitle = {Advances in Neural Information Processing Systems},
  volume = {38},
  doi = {10.52202/085713-4988},
  year = {2025}
}

\end{document}